%% file: main.tex
\documentclass[sigconf,nonacm]{acmart}
\usepackage{xspace}
\usepackage{amsmath}
\usepackage{booktabs}
\usepackage{float}
\usepackage{pgfplots}
\usepgfplotslibrary{groupplots,fillbetween}
\pgfplotsset{compat=1.17}
\input{numbers}

\newcommand{\ours}{\texttt{Tare}\xspace}
\newcommand{\claim}{G_{\mathrm{claim}}}
\newcommand{\aud}{G_{\mathrm{aud}}}
\newcommand{\dtune}{\Delta_{\mathrm{tune}}}
\newcommand{\drep}{\Delta_{\mathrm{rep}}}
\definecolor{mred}{HTML}{C53030}
\definecolor{bdark}{HTML}{22445E}
\definecolor{blight}{HTML}{7FA6C4}

\setcopyright{none}
\copyrightyear{2027}
\acmYear{2027}
\acmConference[AutoR\texorpdfstring{$^2$}{2} @ WSDM '27]{The First Workshop on AutoResearch for Information Retrieval and Recommender Systems}{February 19, 2027}{Hong Kong}
\acmBooktitle{AutoR\texorpdfstring{$^2$}{2} Workshop at WSDM '27, February 19, 2027, Hong Kong}
\acmDOI{}
\acmISBN{}

\begin{document}

\title{Search-Budget Parity Auditing for AutoResearch in Recommender Systems}

\settopmatter{printacmref=false}
\thanks{WSDM 2027 AutoR$^2$ Oral Presentation.}
\author{Zhimei Chen}
\affiliation{%
  \institution{Independent Researcher}
  \country{China}}
\email{zhimeichen.ai@gmail.com}

\author{Mu Chen}
\authornote{Corresponding author.}
\affiliation{%
  \institution{Mohamed bin Zayed University of Artificial Intelligence}
  \country{UAE}}
\email{mu.chen@alumni.uts.edu.au}

\renewcommand{\shortauthors}{Zhimei Chen and Mu Chen}

\begin{abstract}
AutoResearch agents increasingly run the experimental loop of recommender-systems research: they implement a method, tune it on validation data and report its gain over baselines. Such a report is trustworthy only under a hidden premise, namely that the baselines received the same search effort as the method. The loop makes this premise fragile. It keeps editing and re-scoring the method while each baseline typically runs once at its defaults, and the report records the gain but not the number of trials behind each side. A gain obtained in this way can be leak-free, correctly measured and honestly reported, so existing audits of benchmark choice, leakage, metrics and post-hoc selection cannot tell how much of it was bought by search. The question is pressing because recommendation harnesses already feed such gains into papers and deployment decisions. To solve this problem, we present \ours, a budget-parity audit that reads the search budget of each side from the run's trace and re-scores the baseline at the method's budget with a reference curve estimated once per benchmark. It splits every claimed gain into an audited gain, a tuning deficit and a reporting gap. In a controlled study that replaces the agent with a scripted keep-if-better searcher, search asymmetry alone lets each of four recommenders on MovieLens-1M beat its own default by \MLPlaceboClaimMin{} to \MLPlaceboClaimMax{} NDCG@10 points after \NTab{} trials. The audit brings these placebo gains to within \MLPlaceboAudAbsMax{} points of zero, and only \MLCrossAudPos{} of \MLCrossClaimPos{} positive cross-family claims survive it. On Gowalla the inflation is smaller, and for one family the audit removes only \GWRpRemoved\% of a placebo gain, which marks the limit of a random-search reference. Our audit also provides insights into how automated research should account for effort, and its code and raw results will be made publicly available.
\end{abstract}



\maketitle

\begin{figure}[t]
  \centering
  \includegraphics[width=\columnwidth]{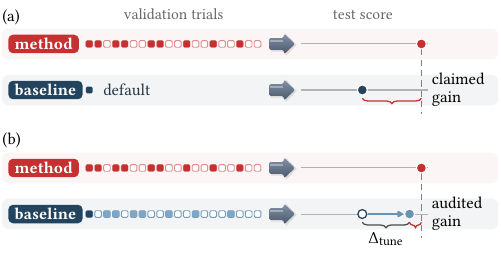}
  \caption{A claimed gain can contain the search effort spent on the method. (a) The loop scores many method configurations on validation data and runs the baseline once at its default. (b) Once the baseline receives the same number of trials, its test score rises by the tuning deficit $\dtune$, and only the audited gain remains.}
  \Description{Two panels, each with a method lane and a baseline lane. A row of small squares shows the validation trials of each lane, filled squares being the trials that improved validation, and a block arrow leads to a horizontal test-score bar. In panel a, the method lane has twenty trials and the baseline lane a single default trial, and a bracket marks the claimed gain between the two bars. In panel b, the baseline lane also has twenty trials, its bar is extended by a light segment labeled tuning deficit, and a small bracket marks the remaining audited gain.}
  \label{fig:teaser}
\end{figure}

\section{Introduction}
Recently, there has been a trend of handing the research loop of recommender systems to AutoResearch agents. Given a dataset and a goal, an agent implements a candidate method, tunes it, compares it with baselines on held-out data and writes up the improvement~\cite{lu2024aiscientist,yamada2025aiscientist,schmidgall2025agentlab,huang2023mlagentbench,chan2025mlebench,jiang2025aide,gottweis2025coscientist,novikov2025alphaevolve}. Language-model agents that interleave reasoning with tool calls~\cite{yao2023react} have already run chemistry experiments~\cite{boiko2023autonomous} and found new mathematical constructions by program search~\cite{romeraparedes2024funsearch}. Harnesses built for recommendation already run this loop end to end~\cite{wang2026selfevolving,kim2026selfevolverec,mu2026evorec,ling2026recharness,li2026autorecsys,lao2026agentx,huang2026try}, and on a recent benchmark agents improved the given backbones on five of six tasks~\cite{tian2026autorse}. Every such report compares two arms. We call the configuration the agent proposes the \textit{method arm} and the strongest comparison the \textit{baseline arm}. The report presumes that both arms had the same chance, that is, a comparable number of configurations scored on validation data, and current evaluations check the reported test gain and whether test data was used correctly~\cite{luo2025automate,zhang2026far}.

However, one concern naturally arises that the loop is itself an optimizer, and it is pointed at only one arm. Figure~\ref{fig:teaser}(a) sketches the situation. The loop edits and re-scores the method many times and keeps each change that raises the validation score (filled squares), while the baseline runs once with the settings of its reference code. A carefully tuned matrix factorization outperformed the results reported for newer methods on MovieLens~10M~\cite{rendle2019difficulty}, six of seven reproducible neural recommenders lost to simple tuned heuristics~\cite{dacrema2019really}, neural ranking models in IR were often compared against weak baselines~\cite{lin2019neural,yang2019critically,kharazmi2016examining}, and with untuned baselines almost every recent model can be presented as the state of the art~\cite{shehzad2023everyone,sun2020evaluating}. Part of a claimed gain may therefore be the search effort itself. Once the baseline receives as many trials as the method (Figure~\ref{fig:teaser}(b)), the gap shrinks by a tuning deficit $\dtune$ that the report never shows. The deficit has stayed out of view because the trial count lives in the trace of a run rather than in its report, and because re-tuning every baseline for every run looks too costly to do routinely. It matters now because harnesses choose which edits to keep from validation feedback over many trials~\cite{huang2026try,ling2026recharness}, the gains of agents on a recent benchmark came largely from hyperparameter tuning, training strategies and ensembling~\cite{tian2026autorse}, and such reports feed deployment decisions and paper drafts faster than reviewers can re-run them. Audits of leakage, metrics and post-hoc selection~\cite{luo2025automate} cannot detect it, since such a comparison can be leak-free and correctly measured.

In this work, we present \ours, a budget-parity audit that measures how much of a claimed gain survives once the baseline receives the method's search budget. First, a \textit{trace ledger} counts the configurations each arm scored on validation data, because effort is recorded only in the trace. Second, a \textit{parity reference curve} gives the expected test score of a baseline after $n$ validation trials. It is estimated once per benchmark from a shared random-search pool, so auditing a run costs almost nothing beyond reading its ledger. Third, an exact \textit{gain decomposition} splits the claimed gain into the audited gain, the tuning deficit and a reporting gap.

Overall, our work exhibits several compelling facets. First, it states budget parity as a checkable condition on AutoResearch claims, written as an identity over quantities any harness can log. Second, the audit is amortized, as its costly part is shared by all runs on a benchmark. Third, a controlled study isolates the mechanism with a scripted keep-if-better searcher. On MovieLens-1M, a model searched for \NTab{} trials appears to beat its own default by \MLPlaceboRelMin--\MLPlaceboRelMax\% in NDCG@10, the audit returns these placebo gains to zero within their intervals, and \MLCrossAudPos{} of \MLCrossClaimPos{} cross-family claims survive. On Gowalla the effect is weaker and exposes a limit of the pool-based reference, which under-tunes one family relative to the searcher.

\section{Related Work}
\noindent\textbf{Baselines in IR and Recommender-Systems Evaluation.} Information retrieval and recommendation have a long record of gains that do not hold against well-tuned baselines~\cite{armstrong2009improvements,lin2019neural}. In recommendation, careful tuning of matrix factorization and of simple neighborhood or linear models changed the ranking of published methods~\cite{rendle2019difficulty,rendle2020neural,dacrema2019really,dacrema2021troubling}. Undocumented tuning can make every method a winner~\cite{shehzad2023everyone}, and broad comparisons of top-$N$ and session-based recommenders find well-tuned simple models hard to beat~\cite{cremonesi2010performance,anelli2022topn,ludewig2021empirical}. Benchmarks and frameworks standardize datasets, splits and tuning protocols~\cite{sun2020evaluating,zhu2022bars,zhao2021recbole,anelli2021elliot,said2014comparative}, and reproducibility studies and surveys show how data splitting, leakage, sampled metrics and significance testing change conclusions~\cite{bellogin2021improving,meng2020exploring,ji2023critical,krichene2022sampled,zangerle2022evaluating,smucker2007comparison,fuhr2017common,jannach2020escaping}. \ours carries this concern from published papers into the research loop, where the effort of each arm can be measured rather than inferred.

\noindent\textbf{Search Budgets in Empirical Comparison.} Re-evaluation under a common tuning budget has overturned published rankings of language models~\cite{melis2018state} and of generative adversarial networks~\cite{lucic2018gans}. Expected validation performance as a function of the number of trials makes the budget part of a reported result~\cite{dodge2019show}, and selection among many configurations biases the selected score upward~\cite{cawley2010overfitting}. Random search provides a reference for such curves~\cite{bergstra2012random}, a budget-matched study traced the early lead of an LLM tuning advisor to the default configuration it starts from~\cite{rodrigues2026llm}. Hyperparameter optimization offers stronger searchers than random search~\cite{bergstra2011algorithms,snoek2012practical,li2018hyperband,akiba2019optuna,feurer2019hyperparameter,bischl2023hyperparameter,hutter2019automl}, and any of them could serve as the reference policy. Similar selection effects were reported in reinforcement learning, metric learning and fine-tuning~\cite{henderson2018deep,musgrave2020metric,dodge2020finetuning}, in studies of run-to-run variance and reproducibility~\cite{bouthillier2019unreproducible,bouthillier2021accounting,gundersen2018state,pineau2021improving} and in critiques of empirical practice~\cite{sculley2018winner,lipton2019troubling}. Adaptive reuse of a holdout, model selection on the evaluation data and undisclosed analytic flexibility inflate reported effects in general~\cite{dwork2015reusable,recht2019imagenet,varma2006bias,simmons2011false,ioannidis2005most,kapoor2023leakage}. \ours applies the expected-maximum idea to the two arms of a single automated comparison.

\noindent\textbf{AutoResearch Systems and Their Audits.} AI scientist systems and engineering agents automate the research loop~\cite{lu2024aiscientist,yamada2025aiscientist,schmidgall2025agentlab,huang2023mlagentbench,chan2025mlebench,wang2025openhands}, recommendation harnesses evolve models and training recipes against fixed reference implementations~\cite{wang2026selfevolving,kim2026selfevolverec,mu2026evorec,ling2026recharness,huang2026try,li2026autorecsys,lao2026agentx,tian2026autorse,beel2025autoreclab}, and how much of an agent's search amounts to hyperparameter tuning is itself under study~\cite{li2026autoresearching,ferreira2026llms}. Agent outputs have been audited for benchmark selection, leakage, metric misuse and post-hoc selection~\cite{luo2025automate}, for gaps between manuscripts and artifacts~\cite{zhang2026far,beel2025sakana}, for fidelity to a reference method~\cite{yu2026beyond} and for in-loop gains that fail to transfer to blind evaluations~\cite{he2026beneath}, and budget-matched checks of compute-heavy claims have been called for~\cite{ding2026autonomous}. Benchmarks measure agents on software engineering, research engineering, paper replication, computational reproducibility and data-driven discovery~\cite{jimenez2024swebench,wijk2024rebench,starace2025paperbench,siegel2024corebench,chen2025scienceagentbench}, human studies assess the ideas they propose~\cite{si2025can}, and agent evaluations have been asked to report cost next to accuracy~\cite{kapoor2024agents}. \ours instead asks how large the gain is once both arms have searched equally often.

\section{Budget-Parity Audit}
\begin{figure*}[t]
  \centering
  \includegraphics[width=\textwidth]{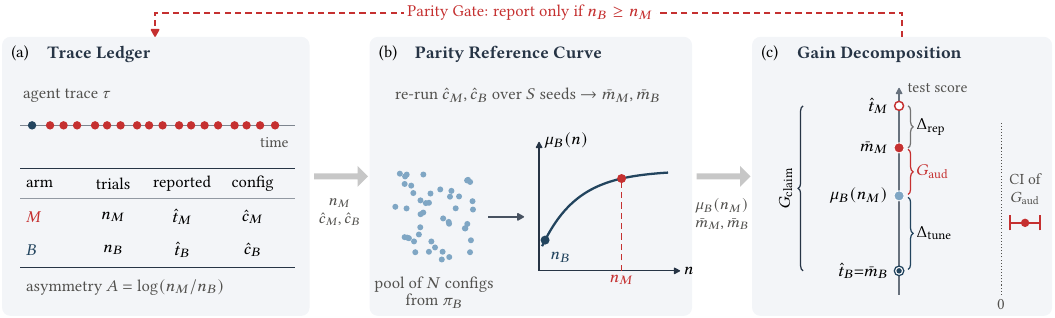}
  \caption{Overview of \ours. (a) The trace ledger counts validation trials per arm and records the reported configurations. (b) The parity reference curve gives the baseline's expected test score after $n$ trials, and reported configurations are re-run. (c) The claimed gain splits into audited gain, tuning deficit and reporting gap.}
  \Description{Three panels connected by arrows. Panel a shows a trace with one baseline evaluation and many method evaluations and a ledger table with trial counts, reported scores and configurations for the method arm M and baseline arm B. Panel b shows a pool of random baseline configurations and a rising curve of expected best test score versus number of trials, with markers at the baseline's and the method's trial counts. Panel c shows the claimed gain bar split into audited gain, tuning deficit and reporting gap, and a confidence interval of the audited gain to the right of zero. A dashed arrow labeled parity gate returns from panel c to panel a.}
  \label{fig:method}
\end{figure*}

After the problem statement, we describe the trace ledger, the parity reference curve and the gain decomposition (Figure~\ref{fig:method}).

\subsection{Preliminary}\label{sec:prelim}
\noindent\textbf{Problem Statement.} An AutoResearch episode receives a dataset $D$, an evaluation protocol $P$ (split, candidate set and metric) and a set of baseline families $\mathcal{B}$. It produces a report and a trace $\tau$ with code versions and evaluation calls. A configuration $c$ is a code version with its hyperparameters and seed, with validation score $v(c)$ and test score $t(c)$ under $P$. Let $\hat{c}_M$ and $\hat{t}_M$ be the reported method configuration and its test score, and $\hat{c}_B$, $\hat{t}_B$ those of the strongest reported baseline $B\in\mathcal{B}$. For arm $k\in\{M,B\}$, let $n_k$ be the number of its configurations scored on validation data in $\tau$. The claimed gain and the search asymmetry are
\begin{equation}\label{eq:claim}
\claim=\hat{t}_M-\hat{t}_B,\qquad A=\log\left(n_M/n_B\right).
\end{equation}
Existing checks examine whether $\hat{t}_M$ and $\hat{t}_B$ were obtained under $P$. They leave $n_M$ and $n_B$ unexamined, so two distortions remain: i) the baseline may sit at a weaker point of its search space than the method sits in its own, and ii) the method's score is the best of $n_M$ validation trials and is optimistically selected~\cite{cawley2010overfitting}.

\subsection{Trace Ledger}\label{sec:ledger}
\noindent\textbf{Instrumented Evaluation.} The harness exposes one evaluation tool, and every call appends the hash of the code version, the hyperparameters, the seed, the split and an arm label to a ledger. Configurations that only re-tune a baseline's reference code count toward that baseline. The ledger yields $n_M$, $n_B$, $A$, $\hat{c}_M$ and $\hat{c}_B$. Calls on the test split are logged separately and reported as protocol violations when they precede selection.

\subsection{Parity Reference Curve}\label{sec:curve}
\noindent\textbf{Expected Best-of-$n$ Score.} For each baseline family $b$ and benchmark $(D,P)$, the audit fixes a search distribution $\pi_b$ over hyperparameters before any episode is audited. It draws a pool of $N$ configurations from $\pi_b$ by random search~\cite{bergstra2012random} and records their validation and test scores. A baseline's search starts from its reference configuration $c_b^0$, so a budget of $n$ trials is $c_b^0$ plus $n-1$ draws. With the pool sorted by validation score, $v_{(1)}\leq\dots\leq v_{(N)}$, and $t_{(i)}$ the test score paired with $v_{(i)}$, the expected test score of the validation-best of these $n$ configurations is
\begin{equation}\label{eq:curve}
\mu_b(n)=\sum_{i=1}^{N} \tilde{t}_{(i)}\Big[\Big(\frac{i}{N}\Big)^{n-1}-\Big(\frac{i-1}{N}\Big)^{n-1}\Big],
\end{equation}
where $\tilde{t}_{(i)}=t_{(i)}$ if $v_{(i)}>v(c_b^0)$ and $\tilde{t}_{(i)}=t(c_b^0)$ otherwise, and $\mu_b(1)=t(c_b^0)$. The estimator carries the expected-maximum idea of~\cite{dodge2019show} from the validation score to the paired test score and anchors it at the default, so two arms that both ran one default trial are audited to a gain of exactly zero.

\subsection{Gain Decomposition}\label{sec:decomp}
\noindent\textbf{Re-Execution.} The audit re-runs $\hat{c}_M$ and $\hat{c}_B$ under $P$ over $S$ seeds and records their mean test scores $\bar{m}_M$ and $\bar{m}_B$. The audited gain and the decomposition of the claimed gain are
\begin{equation}\label{eq:decomp}
\begin{aligned}
\aud&=\bar{m}_M-\mu_B(n_M),\\
\claim&=\aud+\dtune+\drep,
\end{aligned}
\end{equation}
where $\dtune=\mu_B(n_M)-\bar{m}_B$ is the tuning deficit, the score the baseline gains once it receives the method's budget, and $\drep=(\hat{t}_M-\bar{m}_M)-(\hat{t}_B-\bar{m}_B)$ is the reporting gap between reported and re-executed scores. The identity holds by construction. A claimed gain survives the audit if the 95\% interval of $\aud$ lies above zero.

\noindent\textbf{Parity Gate.} The same ledger can act inside the harness. A gate accepts a report only when $n_b\geq n_M$ for every baseline family, which replaces the after-the-fact estimate $\mu_B(n_M)$ with an actual search of the baseline.

\section{Experiments}
\subsection{Setup}
\noindent\textbf{Scope.} A scripted searcher takes the place of the agent loop, so the results show what search asymmetry produces and whether \ours removes it, not how any LLM agent searches.

\noindent\textbf{Data and Protocol.} We use MovieLens-1M~\cite{harper2015movielens} in the implicit-feedback release of~\cite{he2017ncf} and Gowalla check-ins~\cite{cho2011friendship} restricted to the 4{,}000 most visited locations and users with at least 10 visits. These filters are computed over the full period, a transductive catalogue selection shared by both arms. Interactions are split globally by time into 80\% training, 10\% validation and 10\% test, models are fit on the training part, and all items are ranked~\cite{krichene2022sampled}. The metric is NDCG@10~\cite{jarvelin2002cumulated}, reported in points ($\times 100$) on \MLTestUsers{} and \GWTestUsers{} test users.

\noindent\textbf{Models and Arms.} The families are ItemKNN~\cite{sarwar2001item,deshpande2004item}, RP$^3\beta$~\cite{christoffel2015blockbusters,paudel2017updatable}, PureSVD~\cite{cremonesi2010performance,dacrema2021troubling} and EASE~\cite{steck2019embarrassingly}, which are strong closed-form baselines alongside SLIM~\cite{ning2011slim}. All are closed-form and deterministic, so reported and re-executed scores coincide and $\drep=0$ throughout. Each family has one default fixed before the study (ItemKNN with 100 neighbors and no shrinkage, RP$^3\beta$ with $\alpha{=}1$, $\beta{=}0$ and 100 neighbors, PureSVD with 50 factors, EASE with $\lambda{=}250$). The method arm starts from the default, and each trial perturbs one hyperparameter of the incumbent and keeps the change if validation NDCG@10 improves. An episode is one searcher seed, with \MLEpisodes{} episodes of \MLT{} trials per family on MovieLens-1M and \GWEpisodes{} episodes of \GWT{} trials on Gowalla. The baseline arm runs its default once ($n_B=1$), and Table~\ref{tab:placebo} uses $n_M{=}\NTab$, the largest budget run on both datasets. Pools hold \MLPoolN{} and \GWPoolN{} random configurations per family. For the gate, the baseline receives the same searcher with an independent seed.

\noindent\textbf{Statistics.} Every selection, in the searcher, the pools and Eq.~(\ref{eq:curve}), reads validation scores only, and test scores are used for reporting. The episode is the unit of analysis. Intervals are 95\% percentile bootstraps~\cite{efron1993bootstrap} over episodes, so they reflect searcher randomness with the test set, pools and defaults held fixed, and within an episode a gain counts as significant if its paired bootstrap interval over test users lies above zero, following common practice for paired comparisons~\cite{dror2018hitchhiker,demsar2006statistical}. In total, \TotalTrials{} trials were logged. All runs reported here were re-executed on 30 November 2026 with the frozen code and configuration, because the original outputs were no longer available. On MovieLens-1M the split and seven of eight per-user score files reproduce the archived hashes byte for byte, and in the RP$^3\beta$ pool the test score of the default moves by $4{\times}10^{-6}$ NDCG@10, which changes no reported value. On Gowalla the official check-in file was processed again, giving a split of \GWUsers{} users and \GWItems{} locations instead of the archived 11{,}577 and 3{,}875, so its results form a new run whose cause of difference is not established. No job failed. The default anchor in Eq.~(\ref{eq:curve}) was added during analysis on the same split, after an unanchored first version assigned a nonzero gain to two identical default runs. Raw outputs were not changed at any point after the runs.

\begin{table}[t]
\caption{Placebo comparisons at $n_M=\NTab$, $n_B=1$: each family against its own default. NDCG@10 points, episode mean with 95\% bootstrap interval. Sig.: share of episodes (\%) with a significant claimed/audited gain over test users.}
\label{tab:placebo}
\centering
\setlength{\tabcolsep}{2.6pt}\small
\input{tab_placebo}
\end{table}

\begin{figure}[t]
\centering
\begin{tikzpicture}
\begin{groupplot}[group style={group size=2 by 1,horizontal sep=0.35cm,yticklabels at=edge left},width=0.58\columnwidth,height=2.85cm,
  xmode=log,log basis x=10,xtick={1,2,5,10,20,30},xticklabels={1,2,5,10,20,30},xmin=0.9,xmax=34,ymin=-1.15,ymax=3.45,ytick={-1,0,1,2,3},
  tick label style={font=\scriptsize},label style={font=\footnotesize},title style={font=\footnotesize,yshift=-4pt},
  xlabel={$n_M$},grid=major,grid style={black!8},axis line style={black!60},clip=false]
\nextgroupplot[title={MovieLens-1M},ylabel={NDCG@10 points}]
\addplot[black!45,densely dashed,domain=1:30,samples=2,forget plot]{0};
\addplot[name path=mcl,draw=none,forget plot] table[x=n,y=cmin]{doseband_ml1m.dat};
\addplot[name path=mch,draw=none,forget plot] table[x=n,y=cmax]{doseband_ml1m.dat};
\addplot[mred,fill opacity=0.14,draw=none,forget plot] fill between[of=mcl and mch];
\addplot[name path=mal,draw=none,forget plot] table[x=n,y=amin]{doseband_ml1m.dat};
\addplot[name path=mah,draw=none,forget plot] table[x=n,y=amax]{doseband_ml1m.dat};
\addplot[bdark,fill opacity=0.14,draw=none,forget plot] fill between[of=mal and mah];
\addplot[mred,thick,mark=*,mark size=1.3pt,mark options={draw=white,line width=0.3pt}] table[x=n,y=claim]{doseband_ml1m.dat};
\addplot[bdark,thick,mark=square*,mark size=1.3pt,mark options={draw=white,line width=0.3pt}] table[x=n,y=aud]{doseband_ml1m.dat};
\node[anchor=south east,text=mred,font=\scriptsize,inner sep=1pt] at (axis cs:2.6,1.40) {$\claim$};
\node[anchor=south west,text=bdark,font=\scriptsize,inner sep=1pt] at (axis cs:3.6,0.12) {$\aud$};
\nextgroupplot[title={Gowalla}]
\addplot[black!45,densely dashed,domain=1:20,samples=2,forget plot]{0};
\addplot[name path=gcl,draw=none,forget plot] table[x=n,y=cmin]{doseband_gowalla.dat};
\addplot[name path=gch,draw=none,forget plot] table[x=n,y=cmax]{doseband_gowalla.dat};
\addplot[mred,fill opacity=0.14,draw=none,forget plot] fill between[of=gcl and gch];
\addplot[name path=gal,draw=none,forget plot] table[x=n,y=amin]{doseband_gowalla.dat};
\addplot[name path=gah,draw=none,forget plot] table[x=n,y=amax]{doseband_gowalla.dat};
\addplot[bdark,fill opacity=0.14,draw=none,forget plot] fill between[of=gal and gah];
\addplot[mred,thick,mark=*,mark size=1.3pt,mark options={draw=white,line width=0.3pt}] table[x=n,y=claim]{doseband_gowalla.dat};
\addplot[bdark,thick,mark=square*,mark size=1.3pt,mark options={draw=white,line width=0.3pt}] table[x=n,y=aud]{doseband_gowalla.dat};
\end{groupplot}
\end{tikzpicture}
\caption{Placebo gains against the method's budget $n_M$, as means (lines) and ranges (bands) over four families, each averaging 12 (MovieLens-1M) or 8 (Gowalla) episodes. The claimed gain grows with the budget, while the audited gain nears zero at large budgets.}
\Description{Two line charts on a shared vertical scale for MovieLens-1M and Gowalla with the number of method trials on a logarithmic horizontal axis. Lines show the mean over four model families and shaded bands the range across families. The claimed gain rises monotonically with the number of trials. The audited gain dips below zero for small budgets and approaches zero at the largest budgets.}
\label{fig:dose}
\end{figure}
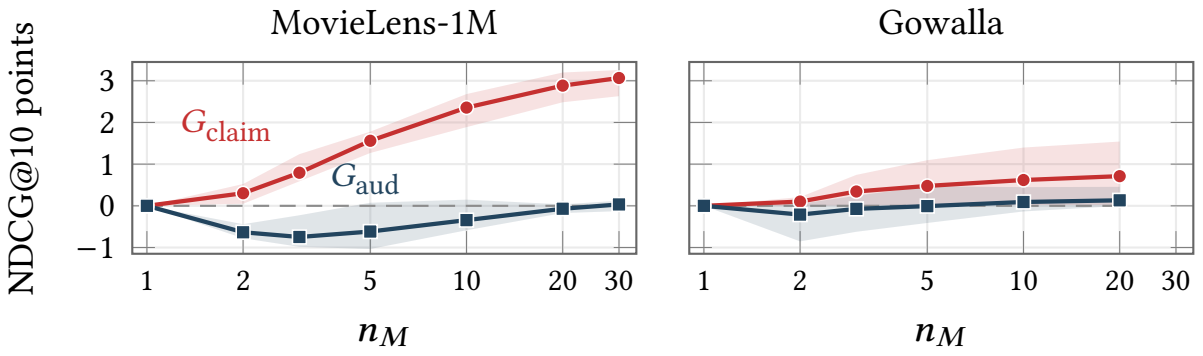

\subsection{Results}
\noindent\textbf{Effect of Budget Asymmetry.} Table~\ref{tab:placebo} compares each family with its own default, so no new method exists in these comparisons. On MovieLens-1M, the searched model claims \MLPlaceboClaimMin--\MLPlaceboClaimMax{} points after \NTab{} trials, a relative gain of \MLPlaceboRelMin--\MLPlaceboRelMax\%, and the claim is significant over test users in every episode. The audited gain is at most \MLPlaceboAudAbsMax{} points in magnitude and all four intervals contain zero. An interval containing zero does not establish equivalence. On Gowalla the claims range from \GWPlaceboClaimMin{} to \GWPlaceboClaimMax{} points. The default of EASE is already near its optimum, which leaves nothing to inflate, while ItemKNN gains \GWPlaceboClaimMax{} points (\GWPlaceboRelMax\%) from search alone. Three of the four audited placebo intervals on Gowalla contain zero. The exception is RP$^3\beta$, where the audit removes \GWRpRemoved\% of a \GWRpClaim-point claim and leaves \GWRpAud{} points, because in this three-dimensional space local search from the default reaches better configurations within \NTab{} trials than random draws are expected to, so $\mu_B$ underestimates equal-effort performance.

\noindent\textbf{Cross-Family Claims.} When a searched family is compared with a different family at its default, all \MLCrossClaimPos{} ordered pairs on MovieLens-1M show a claimed gain whose interval lies above zero. After the audit, \MLCrossAudPos{} remain above zero, \MLCrossAudZero{} contain zero and \MLCrossAudNeg{} lie below zero, so in the last group the family presented as the improvement is the weaker one at equal budget. The tuning deficit amounts to \MLCrossShareMin--\MLCrossShareMax\% of these claims. On Gowalla, \GWCrossClaimPos{} of 12 claims are positive and the same \GWCrossAudPos{} stay positive after the audit, with a median deficit share of \GWCrossShareMed\% (\GWCrossShareMin--\GWCrossShareMax\%). There the audit changes magnitudes more than signs.

\noindent\textbf{Effect of Budget.} Figure~\ref{fig:dose} varies the method's budget. The mean placebo claim grows from \MLClaimTwo{} points at two trials to \MLClaimTab{} at \NTab{} trials on MovieLens-1M and from \GWClaimTwo{} to \GWClaimTab{} on Gowalla. The audited gain is negative at small budgets (\MLAudFive{} points at five trials on MovieLens-1M and \GWAudTwo{} at two trials on Gowalla), because random draws from $\pi_b$ improve faster than local search from the default in this regime. The pool-based audit can thus err in either direction when the reference search policy differs from the loop under audit.

\noindent\textbf{Agreement with the Gate.} The gate replaces the pool estimate with an actual search of the baseline by the same searcher. Over the 12 cross-family pairs per dataset, gated and audited gains differ by \MLGateAudMAD{} points on average on MovieLens-1M and \GWGateAudMAD{} on Gowalla and share the same sign in \MLGateAudSameSign{} of 12 pairs on each. The disagreement on MovieLens-1M involves two intervals that both contain zero. The one on Gowalla is EASE against RP$^3\beta$, with a claimed gain of \GWEaseRpClaim{} points, an audited gain of \GWEaseRpAud{} and a gated gain of \GWEaseRpGate, which again traces to the under-tuned RP$^3\beta$ pool. For placebo pairs the gated gain is zero in expectation by symmetry.

\section{Limitations and Ethical Considerations}
\noindent\textbf{Limitations.} The searcher is scripted, so how asymmetrically LLM agents search remains to be measured on agent traces. The models are closed-form, which sets the reporting gap to zero and leaves it untested. Families trained by stochastic optimization, such as matrix factorization, BPR, variational autoencoders, LightGCN and SASRec~\cite{koren2009matrix,hu2008collaborative,rendle2009bpr,liang2018variational,he2020lightgcn,kang2018sasrec}, would make $\drep$ nonzero and remain to be studied. The pool-based reference was weaker than the searcher for one family, so the reference policy should be at least as strong as the loop under audit. The size of $\dtune$ depends on the chosen defaults and on $\pi_b$, and some selected configurations lie at its boundary. The intervals omit the sampling error of the pools and of the shared test set, and the evidence covers two datasets with one temporal split each, \MLValUsers{} validation users on MovieLens-1M and a Gowalla catalogue selected transductively over all check-ins.

\noindent\textbf{Ethical Considerations.} The study uses public datasets and involves no human subjects. Generative AI was used throughout this work. Anthropic's Claude and OpenAI's Codex were used for code reconstruction, running and coordinating the experiments, review and writing assistance, including drafting the text and figures and checking the citations. The authors take responsibility for all content and claims of this paper.

\section{Conclusion}
A gain reported by an AutoResearch loop mixes the merit of the method with the search spent on it, and \ours separates the two by giving the baseline the method's budget, which removed up to \MLPlaceboClaimMax{} points of search-made gain on MovieLens-1M, while on Gowalla the pool-based reference fell short of an in-loop gate.

\bibliographystyle{ACM-Reference-Format}
\bibliography{refs}

\appendix
\section{Reference Curve Construction}
\begin{figure}[H]
\centering
\includegraphics[width=\columnwidth]{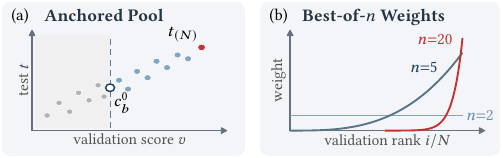}
\caption{The parity reference curve of Figure~\ref{fig:method}(b). (a) Pool anchored at the default. (b) Weights of Eq.~(\ref{eq:curve}).}
\Description{Two panels in the style of Figure 2. Panel a shows pool configurations as dots in the plane of validation and test score, with the default as a hollow circle and the configurations that validate below it shaded. Panel b shows the weight that Eq. 2 gives to each validation rank for two, five and twenty trials, concentrating on the top rank as the number of trials grows.}
\label{fig:appendix}
\end{figure}

Figure~\ref{fig:appendix} expands the parity reference curve of Figure~\ref{fig:method}(b). In (a), the default $c_b^0$ enters every draw set, so a pool configuration that validates below it is never selected and contributes the default's test score instead. In (b), Eq.~(\ref{eq:curve}) weights the configuration at validation rank $i$ by the probability that it is the best of $n{-}1$ random draws, and this weight moves to the top of the ranking as $n$ grows. The curve therefore needs one scored pool per family and benchmark, and auditing a further run requires no additional training.

\end{document}

%% file: numbers.tex
\newcommand{\MLTestUsers}{1{,}008}
\newcommand{\MLValUsers}{523}

\newcommand{\MLEpisodes}{12}
\newcommand{\MLT}{30}
\newcommand{\MLPoolN}{149}
\newcommand{\MLPlaceboClaimMin}{2.48}
\newcommand{\MLPlaceboClaimMax}{3.20}
\newcommand{\MLPlaceboRelMin}{10}
\newcommand{\MLPlaceboRelMax}{14}

\newcommand{\MLCrossClaimPos}{12}
\newcommand{\MLCrossAudPos}{4}
\newcommand{\MLCrossAudNeg}{5}
\newcommand{\MLCrossAudZero}{3}
\newcommand{\MLGateAudMAD}{0.09}
\newcommand{\MLGateAudSameSign}{11}

\newcommand{\MLCrossShareMin}{81}
\newcommand{\MLCrossShareMax}{144}

\newcommand{\MLPlaceboAudAbsMax}{0.17}

\newcommand{\MLClaimTwo}{0.30}

\newcommand{\MLAudFive}{$-$0.62}

\newcommand{\MLClaimTab}{2.88}

\newcommand{\GWTestUsers}{5{,}091}

\newcommand{\GWUsers}{11{,}584}
\newcommand{\GWItems}{3{,}873}
\newcommand{\GWEpisodes}{8}
\newcommand{\GWT}{20}
\newcommand{\GWPoolN}{99}
\newcommand{\GWPlaceboClaimMin}{0.02}
\newcommand{\GWPlaceboClaimMax}{1.54}

\newcommand{\GWPlaceboRelMax}{24}

\newcommand{\GWCrossClaimPos}{7}
\newcommand{\GWCrossAudPos}{7}

\newcommand{\GWGateAudMAD}{0.13}

\newcommand{\GWCrossShareMed}{12}
\newcommand{\GWCrossShareMin}{7}
\newcommand{\GWCrossShareMax}{75}

\newcommand{\GWRpClaim}{0.99}
\newcommand{\GWRpAud}{0.46}
\newcommand{\GWRpRemoved}{54}
\newcommand{\GWEaseRpAud}{0.18}
\newcommand{\GWEaseRpGate}{$-$0.28}
\newcommand{\GWEaseRpClaim}{0.71}

\newcommand{\GWClaimTwo}{0.10}
\newcommand{\GWAudTwo}{$-$0.21}

\newcommand{\GWClaimTab}{0.71}

\newcommand{\TotalTrials}{3{,}080}

\newcommand{\NTab}{20}

%% file: tab_placebo.tex
\begin{tabular}{@{}lccccc@{}}
\toprule
Family & Default & $G_{\mathrm{claim}}$ & $\Delta_{\mathrm{tune}}$ & $G_{\mathrm{aud}}$ & Sig. \\
\midrule
\multicolumn{6}{l}{\textit{MovieLens-1M} (1{,}008 test users, 12 episodes per family)}\\
ItemKNN & 23.63 & +3.20 {\scriptsize\textcolor{black!55}{[+3.10, +3.29]}} & +3.16 & +0.04 {\scriptsize\textcolor{black!55}{[$-$0.06, +0.13]}} & 100/0\\
RP$^3\beta$ & 24.01 & +2.99 {\scriptsize\textcolor{black!55}{[+2.81, +3.15]}} & +3.06 & $-$0.07 {\scriptsize\textcolor{black!55}{[$-$0.25, +0.09]}} & 100/0\\
PureSVD & 23.98 & +2.86 {\scriptsize\textcolor{black!55}{[+2.38, +3.26]}} & +3.04 & $-$0.17 {\scriptsize\textcolor{black!55}{[$-$0.66, +0.23]}} & 100/0\\
EASE & 25.04 & +2.48 {\scriptsize\textcolor{black!55}{[+2.33, +2.61]}} & +2.56 & $-$0.07 {\scriptsize\textcolor{black!55}{[$-$0.22, +0.06]}} & 100/8\\
\addlinespace[1pt]
\multicolumn{6}{l}{\textit{Gowalla} (5{,}091 test users, 8 episodes per family)}\\
ItemKNN & 6.54 & +1.54 {\scriptsize\textcolor{black!55}{[+1.51, +1.57]}} & +1.53 & +0.01 {\scriptsize\textcolor{black!55}{[$-$0.01, +0.04]}} & 100/0\\
RP$^3\beta$ & 8.37 & +0.99 {\scriptsize\textcolor{black!55}{[+0.80, +1.15]}} & +0.53 & +0.46 {\scriptsize\textcolor{black!55}{[+0.27, +0.62]}} & 100/75\\
PureSVD & 6.17 & +0.30 {\scriptsize\textcolor{black!55}{[+0.05, +0.65]}} & +0.24 & +0.06 {\scriptsize\textcolor{black!55}{[$-$0.19, +0.42]}} & 38/38\\
EASE & 9.06 & +0.02 {\scriptsize\textcolor{black!55}{[+0.01, +0.03]}} & +0.02 & $-$0.00 {\scriptsize\textcolor{black!55}{[$-$0.01, +0.00]}} & 0/0\\
\bottomrule
\end{tabular}

%% file: refs.bib
@inproceedings{armstrong2009improvements,
  title = {Improvements That Don't Add Up: Ad-Hoc Retrieval Results Since 1998},
  author = {Timothy G. Armstrong and Alistair Moffat and William Webber and Justin Zobel},
  booktitle = {Proceedings of the 18th ACM Conference on Information and Knowledge Management (CIKM)},
  pages = {601--610},
  year = {2009},
  doi = {10.1145/1645953.1646031}
}

@article{lin2019neural,
  title = {The Neural Hype and Comparisons Against Weak Baselines},
  author = {Jimmy Lin},
  journal = {ACM SIGIR Forum},
  volume = {52},
  number = {2},
  pages = {40--51},
  year = {2019},
  doi = {10.1145/3308774.3308781}
}

@inproceedings{dacrema2019really,
  title = {Are We Really Making Much Progress? {A} Worrying Analysis of Recent Neural Recommendation Approaches},
  author = {Maurizio {Ferrari Dacrema} and Paolo Cremonesi and Dietmar Jannach},
  booktitle = {Proceedings of the 13th ACM Conference on Recommender Systems (RecSys)},
  pages = {101--109},
  year = {2019},
  doi = {10.1145/3298689.3347058}
}

@article{dacrema2021troubling,
  title = {A Troubling Analysis of Reproducibility and Progress in Recommender Systems Research},
  author = {Maurizio {Ferrari Dacrema} and Simone Boglio and Paolo Cremonesi and Dietmar Jannach},
  journal = {ACM Transactions on Information Systems},
  volume = {39},
  number = {2},
  pages = {20:1--20:49},
  year = {2021},
  doi = {10.1145/3434185}
}

@inproceedings{sun2020evaluating,
  title = {Are We Evaluating Rigorously? Benchmarking Recommendation for Reproducible Evaluation and Fair Comparison},
  author = {Zhu Sun and Di Yu and Hui Fang and Jie Yang and Xinghua Qu and Jie Zhang and Cong Geng},
  booktitle = {Proceedings of the 14th ACM Conference on Recommender Systems (RecSys)},
  pages = {23--32},
  year = {2020},
  doi = {10.1145/3383313.3412489}
}

@inproceedings{rendle2020neural,
  title = {Neural Collaborative Filtering vs. Matrix Factorization Revisited},
  author = {Steffen Rendle and Walid Krichene and Li Zhang and John Anderson},
  booktitle = {Proceedings of the 14th ACM Conference on Recommender Systems (RecSys)},
  pages = {240--248},
  year = {2020},
  doi = {10.1145/3383313.3412488}
}

@inproceedings{anelli2022topn,
  title = {Top-{N} Recommendation Algorithms: A Quest for the State-of-the-Art},
  author = {Vito Walter Anelli and Alejandro Bellog{\'\i}n and Tommaso {Di Noia} and Dietmar Jannach and Claudio Pomo},
  booktitle = {Proceedings of the 30th ACM Conference on User Modeling, Adaptation and Personalization (UMAP)},
  pages = {121--131},
  year = {2022},
  doi = {10.1145/3503252.3531292}
}

@inproceedings{shehzad2023everyone,
  title = {Everyone's a Winner! {On} Hyperparameter Tuning of Recommendation Models},
  author = {Faisal Shehzad and Dietmar Jannach},
  booktitle = {Proceedings of the 17th ACM Conference on Recommender Systems (RecSys)},
  pages = {652--657},
  year = {2023},
  doi = {10.1145/3604915.3609488}
}

@article{krichene2022sampled,
  title = {On Sampled Metrics for Item Recommendation},
  author = {Walid Krichene and Steffen Rendle},
  journal = {Communications of the ACM},
  volume = {65},
  number = {7},
  pages = {75--83},
  year = {2022},
  doi = {10.1145/3535335}
}

@article{harper2015movielens,
  title = {The {MovieLens} Datasets: History and Context},
  author = {F. Maxwell Harper and Joseph A. Konstan},
  journal = {ACM Transactions on Interactive Intelligent Systems},
  volume = {5},
  number = {4},
  pages = {19:1--19:19},
  year = {2015},
  doi = {10.1145/2827872}
}

@inproceedings{steck2019embarrassingly,
  title = {Embarrassingly Shallow Autoencoders for Sparse Data},
  author = {Harald Steck},
  booktitle = {Proceedings of The World Wide Web Conference (WWW)},
  pages = {3251--3257},
  year = {2019},
  doi = {10.1145/3308558.3313710}
}

@inproceedings{he2020lightgcn,
  title = {{LightGCN}: Simplifying and Powering Graph Convolution Network for Recommendation},
  author = {Xiangnan He and Kuan Deng and Xiang Wang and Yan Li and Yongdong Zhang and Meng Wang},
  booktitle = {Proceedings of the 43rd International ACM SIGIR Conference on Research and Development in Information Retrieval (SIGIR)},
  pages = {639--648},
  year = {2020},
  doi = {10.1145/3397271.3401063}
}

@inproceedings{rendle2009bpr,
  title = {{BPR}: Bayesian Personalized Ranking from Implicit Feedback},
  author = {Steffen Rendle and Christoph Freudenthaler and Zeno Gantner and Lars Schmidt-Thieme},
  booktitle = {Proceedings of the 25th Conference on Uncertainty in Artificial Intelligence (UAI)},
  year = {2009}
}

@inproceedings{akiba2019optuna,
  title = {Optuna: A Next-Generation Hyperparameter Optimization Framework},
  author = {Takuya Akiba and Shotaro Sano and Toshihiko Yanase and Takeru Ohta and Masanori Koyama},
  booktitle = {Proceedings of the 25th ACM SIGKDD International Conference on Knowledge Discovery and Data Mining (KDD)},
  pages = {2623--2631},
  year = {2019},
  doi = {10.1145/3292500.3330701}
}

@article{bergstra2012random,
  title = {Random Search for Hyper-Parameter Optimization},
  author = {James Bergstra and Yoshua Bengio},
  journal = {Journal of Machine Learning Research},
  volume = {13},
  pages = {281--305},
  year = {2012}
}

@article{cawley2010overfitting,
  title = {On Over-Fitting in Model Selection and Subsequent Selection Bias in Performance Evaluation},
  author = {Gavin C. Cawley and Nicola L. C. Talbot},
  journal = {Journal of Machine Learning Research},
  volume = {11},
  pages = {2079--2107},
  year = {2010}
}

@article{beel2025sakana,
  title = {Evaluating {Sakana's} {AI} Scientist: Bold Claims, Mixed Results, and a Promising Future?},
  author = {Joeran Beel and Min-Yen Kan and Moritz Baumgart},
  journal = {ACM SIGIR Forum},
  volume = {59},
  number = {1},
  pages = {1--20},
  year = {2025},
  doi = {10.1145/3769733.3769747}
}

@article{kapoor2024agents,
  title = {AI Agents That Matter},
  author = {Sayash Kapoor and Benedikt Stroebl and Zachary S. Siegel and Nitya Nadgir and Arvind Narayanan},
  journal = {arXiv preprint arXiv:2407.01502},
  year = {2024}
}

@article{lu2024aiscientist,
  title = {The AI Scientist: Towards Fully Automated Open-Ended Scientific Discovery},
  author = {Chris Lu and Cong Lu and Robert Tjarko Lange and Jakob Foerster and Jeff Clune and David Ha},
  journal = {arXiv preprint arXiv:2408.06292},
  year = {2024}
}

@article{yamada2025aiscientist,
  title = {The AI Scientist-v2: Workshop-Level Automated Scientific Discovery via Agentic Tree Search},
  author = {Yutaro Yamada and Robert Tjarko Lange and Cong Lu and Shengran Hu and Chris Lu and Jakob Foerster and Jeff Clune and David Ha},
  journal = {arXiv preprint arXiv:2504.08066},
  year = {2025}
}

@article{schmidgall2025agentlab,
  title = {Agent Laboratory: Using LLM Agents as Research Assistants},
  author = {Samuel Schmidgall and Yusheng Su and Ze Wang and Ximeng Sun and Jialian Wu and Xiaodong Yu and Jiang Liu and Michael Moor and Zicheng Liu and Emad Barsoum},
  journal = {arXiv preprint arXiv:2501.04227},
  year = {2025}
}

@article{huang2023mlagentbench,
  title = {MLAgentBench: Evaluating Language Agents on Machine Learning Experimentation},
  author = {Qian Huang and Jian Vora and Percy Liang and Jure Leskovec},
  journal = {arXiv preprint arXiv:2310.03302},
  year = {2023}
}

@article{luo2025automate,
  title = {The More You Automate, the Less You See: Hidden Pitfalls of AI Scientist Systems},
  author = {Ziming Luo and Atoosa Kasirzadeh and Nihar B. Shah},
  journal = {arXiv preprint arXiv:2509.08713},
  year = {2025}
}

@article{beel2025autoreclab,
  title = {From AutoRecSys to AutoRecLab: A Call to Build, Evaluate, and Govern Autonomous Recommender-Systems Research Labs},
  author = {Joeran Beel and Bela Gipp and Tobias Vente and Moritz Baumgart and Philipp Meister},
  journal = {arXiv preprint arXiv:2510.18104},
  year = {2025}
}

@article{zhang2026far,
  title = {How Far Are We From True Auto-Research?},
  author = {Zhengxin Zhang and Ning Wang and Sainyam Galhotra and Claire Cardie},
  journal = {arXiv preprint arXiv:2605.19156},
  year = {2026}
}

@article{ding2026autonomous,
  title = {Autonomous Research Agents: A Survey of AI Scientists and the Verification Gap},
  author = {Tianyu Ding and Aditya Nannapaneni and Bingfan Liu and Ling Zhang},
  journal = {arXiv preprint arXiv:2608.05179},
  year = {2026}
}

@article{yu2026beyond,
  title = {Beyond Execution: Auditing Experimental Fidelity in LLM-Driven Scientific Research},
  author = {Lezhi Yu and Xiaogang Xu and Yuhua Zhou and Shuibing He and Aimin Pan},
  journal = {arXiv preprint arXiv:2608.26753},
  year = {2026}
}

@article{tian2026autorse,
  title = {AutoRSE: Evaluating LLM Agents as Recommendation Engineers for Self-Evolving Recommender Systems},
  author = {Rui Tian and Yi Fang and Yejin Hua and Du Wang and Yuzhe Wang and Minxuan Shan and Zirui Ren and Xinyu Lin and Chongming Gao and Wenjie Wang and others},
  journal = {arXiv preprint arXiv:2610.37228},
  year = {2026}
}

@article{wang2026selfevolving,
  title = {Self-Evolving Recommendation System: End-To-End Autonomous Model Optimization With LLM Agents},
  author = {Haochen Wang and Yi Wu and Daryl Chang and Li Wei and Lukasz Heldt},
  journal = {arXiv preprint arXiv:2602.10226},
  year = {2026}
}

@article{kim2026selfevolverec,
  title = {Self-EvolveRec: Self-Evolving Recommender Systems with LLM-based Directional Feedback},
  author = {Sein Kim and Sangwu Park and Hongseok Kang and Wonjoong Kim and Jimin Seo and Yeonjun In and Kanghoon Yoon and Hyunsik Jeon and Chanyoung Park},
  journal = {arXiv preprint arXiv:2602.12612},
  year = {2026}
}

@article{mu2026evorec,
  title = {EvoRec: Self Evolving Agentic Recommender Systems},
  author = {Lingyu Mu and Hao Deng and Haibo Xing and Jinxin Hu and Yu Zhang and Xiaoyi Zeng},
  journal = {arXiv preprint arXiv:2606.28368},
  year = {2026}
}

@article{ling2026recharness,
  title = {RecHarness: A Bandit-Routed Agentic Harness for Self-Evolving Recommender Systems},
  author = {Haoran Ling and Yuecheng Li and Zeyu Song and Jing Yao and Shuwen Kang and Songcheng Ren and Chi Lu and Wenjin Wu and Peng Jiang},
  journal = {arXiv preprint arXiv:2607.29241},
  year = {2026}
}

@article{huang2026try,
  title = {Try Before You Evolve: Ranking-Scored Trials for Recursive Self-Improvement of Recommender Systems},
  author = {Xu Huang and Jiawei Feng and Jiancan Wu},
  journal = {arXiv preprint arXiv:2610.39352},
  year = {2026}
}

@article{li2026autorecsys,
  title = {{Auto-RecSys}: Harnessing Autonomous Research Agents for Industry-Scale Recommender System},
  author = {Ming Li and Dai Li and Xuying Ning and Bo Sun and Rui Li and Yi Zhang and Silvia Gong and Xuan Cao and Rui Li and Cornelia Carapcea and others},
  journal = {arXiv preprint arXiv:2609.10922},
  year = {2026}
}

@article{lao2026agentx,
  title = {AgentX: Towards Agent-Driven Self-Iteration of Industrial Recommender Systems},
  author = {Changxin Lao and Fei Pan and Guozhuang Ma and Han Li and Huihuang Lin and Jijun Shi and Kangzhi Zhao and Kun Gai and Mo Zhou and Qinqin Zhou and others},
  journal = {arXiv preprint arXiv:2606.26859},
  year = {2026}
}

@article{rendle2019difficulty,
  title = {On the Difficulty of Evaluating Baselines: A Study on Recommender Systems},
  author = {Steffen Rendle and Li Zhang and Yehuda Koren},
  journal = {arXiv preprint arXiv:1905.01395},
  year = {2019}
}

@inproceedings{chan2025mlebench,
  title = {MLE-bench: Evaluating Machine Learning Agents on Machine Learning Engineering},
  author = {Jun Shern Chan and Neil Chowdhury and Oliver Jaffe and James Aung and Dane Sherburn and Evan Mays and Giulio Starace and Kevin Liu and Leon Maksin and Tejal Patwardhan and others},
  booktitle = {International Conference on Learning Representations (ICLR)},
  year = {2025}
}

@inproceedings{wang2025openhands,
  title = {OpenHands: An Open Platform for AI Software Developers as Generalist Agents},
  author = {Xingyao Wang and Boxuan Li and Yufan Song and Frank F. Xu and Xiangru Tang and Mingchen Zhuge and Jiayi Pan and Yueqi Song and Bowen Li and Jaskirat Singh and others},
  booktitle = {International Conference on Learning Representations (ICLR)},
  year = {2025}
}

@inproceedings{dodge2019show,
  title = {Show Your Work: Improved Reporting of Experimental Results},
  author = {Jesse Dodge and Suchin Gururangan and Dallas Card and Roy Schwartz and Noah A. Smith},
  booktitle = {Proceedings of the 2019 Conference on Empirical Methods in Natural Language Processing (EMNLP-IJCNLP)},
  year = {2019}
}

@inproceedings{lucic2018gans,
  title = {Are GANs Created Equal? A Large-Scale Study},
  author = {Mario Lucic and Karol Kurach and Marcin Michalski and Sylvain Gelly and Olivier Bousquet},
  booktitle = {Advances in Neural Information Processing Systems (NeurIPS)},
  year = {2018}
}

@inproceedings{bouthillier2021accounting,
  title = {Accounting for Variance in Machine Learning Benchmarks},
  author = {Xavier Bouthillier and Pierre Delaunay and Mirko Bronzi and Assya Trofimov and Brennan Nichyporuk and Justin Szeto and Nazanin Mohammadi Sepahvand and Edward Raff and Kanika Madan and Vikram Voleti and others},
  booktitle = {Proceedings of Machine Learning and Systems (MLSys)},
  volume = {3},
  year = {2021}
}

@inproceedings{melis2018state,
  title = {On the State of the Art of Evaluation in Neural Language Models},
  author = {Gábor Melis and Chris Dyer and Phil Blunsom},
  booktitle = {International Conference on Learning Representations (ICLR)},
  year = {2018}
}

@article{li2026autoresearching,
  title = {Auto Researching, not Hyperparameter Tuning: Convergence Analysis of 10,000 Experiments},
  author = {Xiaoyi Li},
  journal = {arXiv preprint arXiv:2603.15916},
  year = {2026}
}

@article{ferreira2026llms,
  title = {Can {LLMs} Beat Classical Hyperparameter Optimization Algorithms? {A} Study on autoresearch},
  author = {Fabio Ferreira and Lucca Wobbe and Arjun Krishnakumar and Frank Hutter and Arber Zela},
  journal = {arXiv preprint arXiv:2603.24647},
  year = {2026}
}

@inproceedings{he2017ncf,
  title = {Neural Collaborative Filtering},
  author = {Xiangnan He and Lizi Liao and Hanwang Zhang and Liqiang Nie and Xia Hu and Tat-Seng Chua},
  booktitle = {Proceedings of the 26th International Conference on World Wide Web (WWW)},
  pages = {173--182},
  year = {2017},
  doi = {10.1145/3038912.3052569}
}

@inproceedings{cho2011friendship,
  title = {Friendship and Mobility: User Movement in Location-Based Social Networks},
  author = {Eunjoon Cho and Seth A. Myers and Jure Leskovec},
  booktitle = {Proceedings of the 17th ACM SIGKDD International Conference on Knowledge Discovery and Data Mining (KDD)},
  pages = {1082--1090},
  year = {2011},
  doi = {10.1145/2020408.2020579}
}

@article{rodrigues2026llm,
  title   = {When Is an {LLM} Worth It for Hyperparameter Optimization? {A} Budget-Matched Study on Tabular Data Finds the Warm-Start Is a Default Configuration, Not the Model},
  author  = {Carson Rodrigues and Oysturn Vas and Isaiah Abner DCosta and Nithish Kumar Prabhakaran},
  journal = {arXiv preprint arXiv:2606.21641},
  year    = {2026}
}

@article{he2026beneath,
  title   = {Beneath the Diff: Diagnosing and Mitigating Algorithmic Mode Collapse in Code-Level Autonomous Research Loops},
  author  = {Bowei He and Weixu Zhang and Yili Jin and Xue Liu},
  journal = {arXiv preprint arXiv:2609.00077},
  year    = {2026}
}

@inproceedings{yang2019critically,
  title = {Critically Examining the ``Neural Hype'': Weak Baselines and the Additivity of Effectiveness Gains from Neural Ranking Models},
  author = {Wei Yang and Kuang Lu and Peilin Yang and Jimmy Lin},
  booktitle = {Proceedings of the 42nd International ACM SIGIR Conference on Research and Development in Information Retrieval (SIGIR)},
  pages = {1129--1132},
  year = {2019},
  doi = {10.1145/3331184.3331340}
}

@article{kharazmi2016examining,
  title = {Examining Additivity and Weak Baselines},
  author = {Sadegh Kharazmi and Falk Scholer and David Vallet and Mark Sanderson},
  journal = {ACM Transactions on Information Systems},
  volume = {34},
  number = {4},
  pages = {23:1--23:18},
  year = {2016},
  doi = {10.1145/2882782}
}

@article{fuhr2017common,
  title = {Some Common Mistakes in {IR} Evaluation, and How They Can Be Avoided},
  author = {Norbert Fuhr},
  journal = {ACM SIGIR Forum},
  volume = {51},
  number = {3},
  pages = {32--41},
  year = {2017},
  doi = {10.1145/3190580.3190586}
}

@inproceedings{smucker2007comparison,
  title = {A Comparison of Statistical Significance Tests for Information Retrieval Evaluation},
  author = {Mark D. Smucker and James Allan and Ben Carterette},
  booktitle = {Proceedings of the 16th ACM Conference on Information and Knowledge Management (CIKM)},
  pages = {623--632},
  year = {2007},
  doi = {10.1145/1321440.1321528}
}

@inproceedings{cremonesi2010performance,
  title = {Performance of Recommender Algorithms on Top-{N} Recommendation Tasks},
  author = {Paolo Cremonesi and Yehuda Koren and Roberto Turrin},
  booktitle = {Proceedings of the 4th ACM Conference on Recommender Systems (RecSys)},
  pages = {39--46},
  year = {2010},
  doi = {10.1145/1864708.1864721}
}

@inproceedings{said2014comparative,
  title = {Comparative Recommender System Evaluation: Benchmarking Recommendation Frameworks},
  author = {Alan Said and Alejandro Bellog{\'\i}n},
  booktitle = {Proceedings of the 8th ACM Conference on Recommender Systems (RecSys)},
  pages = {129--136},
  year = {2014},
  doi = {10.1145/2645710.2645746}
}

@article{bellogin2021improving,
  title = {Improving Accountability in Recommender Systems Research through Reproducibility},
  author = {Alejandro Bellog{\'\i}n and Alan Said},
  journal = {User Modeling and User-Adapted Interaction},
  volume = {31},
  pages = {941--977},
  year = {2021},
  doi = {10.1007/s11257-021-09302-x}
}

@article{ludewig2021empirical,
  title = {Empirical Analysis of Session-Based Recommendation Algorithms},
  author = {Malte Ludewig and Noemi Mauro and Sara Latifi and Dietmar Jannach},
  journal = {User Modeling and User-Adapted Interaction},
  volume = {31},
  pages = {149--181},
  year = {2021},
  doi = {10.1007/s11257-020-09277-1}
}

@inproceedings{zhu2022bars,
  title = {{BARS}: Towards Open Benchmarking for Recommender Systems},
  author = {Jieming Zhu and Quanyu Dai and Liangcai Su and Rong Ma and Jinyang Liu and Guohao Cai and Xi Xiao and Rui Zhang},
  booktitle = {Proceedings of the 45th International ACM SIGIR Conference on Research and Development in Information Retrieval (SIGIR)},
  pages = {2912--2923},
  year = {2022},
  doi = {10.1145/3477495.3531723}
}

@inproceedings{zhao2021recbole,
  title = {{RecBole}: Towards a Unified, Comprehensive and Efficient Framework for Recommendation Algorithms},
  author = {Wayne Xin Zhao and Shanlei Mu and Yupeng Hou and Zihan Lin and Yushuo Chen and Xingyu Pan and Kaiyuan Li and Yujie Lu and Hui Wang and Changxin Tian and others},
  booktitle = {Proceedings of the 30th ACM International Conference on Information and Knowledge Management (CIKM)},
  pages = {4653--4664},
  year = {2021},
  doi = {10.1145/3459637.3482016}
}

@inproceedings{anelli2021elliot,
  title = {Elliot: A Comprehensive and Rigorous Framework for Reproducible Recommender Systems Evaluation},
  author = {Vito Walter Anelli and Alejandro Bellog{\'\i}n and Antonio Ferrara and Daniele Malitesta and Felice Antonio Merra and Claudio Pomo and Francesco Maria Donini and Tommaso {Di Noia}},
  booktitle = {Proceedings of the 44th International ACM SIGIR Conference on Research and Development in Information Retrieval (SIGIR)},
  pages = {2405--2414},
  year = {2021},
  doi = {10.1145/3404835.3463245}
}

@article{ji2023critical,
  title = {A Critical Study on Data Leakage in Recommender System Offline Evaluation},
  author = {Yitong Ji and Aixin Sun and Jie Zhang and Chenliang Li},
  journal = {ACM Transactions on Information Systems},
  volume = {41},
  number = {3},
  pages = {75:1--75:27},
  year = {2023},
  doi = {10.1145/3569930}
}

@inproceedings{meng2020exploring,
  title = {Exploring Data Splitting Strategies for the Evaluation of Recommendation Models},
  author = {Zaiqiao Meng and Richard McCreadie and Craig Macdonald and Iadh Ounis},
  booktitle = {Proceedings of the 14th ACM Conference on Recommender Systems (RecSys)},
  pages = {681--686},
  year = {2020},
  doi = {10.1145/3383313.3418479}
}

@article{zangerle2022evaluating,
  title = {Evaluating Recommender Systems: Survey and Framework},
  author = {Eva Zangerle and Christine Bauer},
  journal = {ACM Computing Surveys},
  volume = {55},
  number = {8},
  pages = {170:1--170:38},
  year = {2023},
  doi = {10.1145/3556536}
}

@article{jannach2020escaping,
  title = {Escaping the {McNamara} Fallacy: Toward More Impactful Recommender Systems Research},
  author = {Dietmar Jannach and Christine Bauer},
  journal = {AI Magazine},
  volume = {41},
  number = {4},
  pages = {79--95},
  year = {2020},
  doi = {10.1609/aimag.v41i4.5312}
}

@inproceedings{henderson2018deep,
  title = {Deep Reinforcement Learning That Matters},
  author = {Peter Henderson and Riashat Islam and Philip Bachman and Joelle Pineau and Doina Precup and David Meger},
  booktitle = {Proceedings of the AAAI Conference on Artificial Intelligence},
  volume = {32},
  year = {2018}
}

@article{lipton2019troubling,
  title = {Troubling Trends in Machine Learning Scholarship},
  author = {Zachary C. Lipton and Jacob Steinhardt},
  journal = {Queue},
  volume = {17},
  number = {1},
  pages = {45--77},
  year = {2019},
  doi = {10.1145/3317287.3328534}
}

@inproceedings{sculley2018winner,
  title = {Winner's Curse? {On} Pace, Progress, and Empirical Rigor},
  author = {D. Sculley and Jasper Snoek and Alex Wiltschko and Ali Rahimi},
  booktitle = {ICLR 2018 Workshop Track},
  year = {2018}
}

@inproceedings{musgrave2020metric,
  title = {A Metric Learning Reality Check},
  author = {Kevin Musgrave and Serge Belongie and Ser-Nam Lim},
  booktitle = {Proceedings of the European Conference on Computer Vision (ECCV)},
  pages = {681--699},
  year = {2020},
  doi = {10.1007/978-3-030-58595-2_41}
}

@inproceedings{bouthillier2019unreproducible,
  title = {Unreproducible Research is Reproducible},
  author = {Xavier Bouthillier and C{\'e}sar Laurent and Pascal Vincent},
  booktitle = {Proceedings of the 36th International Conference on Machine Learning (ICML)},
  pages = {725--734},
  year = {2019}
}

@inproceedings{gundersen2018state,
  title = {State of the Art: Reproducibility in Artificial Intelligence},
  author = {Odd Erik Gundersen and Sigbj{\o}rn Kjensmo},
  booktitle = {Proceedings of the AAAI Conference on Artificial Intelligence},
  volume = {32},
  year = {2018}
}

@article{pineau2021improving,
  title = {Improving Reproducibility in Machine Learning Research (A Report from the {NeurIPS} 2019 Reproducibility Program)},
  author = {Joelle Pineau and Philippe Vincent-Lamarre and Koustuv Sinha and Vincent Larivi{\`e}re and Alina Beygelzimer and Florence d'Alch{\'e}-Buc and Emily Fox and Hugo Larochelle},
  journal = {Journal of Machine Learning Research},
  volume = {22},
  number = {164},
  pages = {1--20},
  year = {2021}
}

@article{kapoor2023leakage,
  title = {Leakage and the Reproducibility Crisis in Machine-Learning-Based Science},
  author = {Sayash Kapoor and Arvind Narayanan},
  journal = {Patterns},
  volume = {4},
  number = {9},
  pages = {100804},
  year = {2023},
  doi = {10.1016/j.patter.2023.100804}
}

@article{varma2006bias,
  title = {Bias in Error Estimation When Using Cross-Validation for Model Selection},
  author = {Sudhir Varma and Richard Simon},
  journal = {BMC Bioinformatics},
  volume = {7},
  pages = {91},
  year = {2006},
  doi = {10.1186/1471-2105-7-91}
}

@article{dwork2015reusable,
  title = {The Reusable Holdout: Preserving Validity in Adaptive Data Analysis},
  author = {Cynthia Dwork and Vitaly Feldman and Moritz Hardt and Toniann Pitassi and Omer Reingold and Aaron Roth},
  journal = {Science},
  volume = {349},
  number = {6248},
  pages = {636--638},
  year = {2015},
  doi = {10.1126/science.aaa9375}
}

@inproceedings{recht2019imagenet,
  title = {Do {ImageNet} Classifiers Generalize to {ImageNet}?},
  author = {Benjamin Recht and Rebecca Roelofs and Ludwig Schmidt and Vaishaal Shankar},
  booktitle = {Proceedings of the 36th International Conference on Machine Learning (ICML)},
  pages = {5389--5400},
  year = {2019}
}

@article{simmons2011false,
  title = {False-Positive Psychology: Undisclosed Flexibility in Data Collection and Analysis Allows Presenting Anything as Significant},
  author = {Joseph P. Simmons and Leif D. Nelson and Uri Simonsohn},
  journal = {Psychological Science},
  volume = {22},
  number = {11},
  pages = {1359--1366},
  year = {2011},
  doi = {10.1177/0956797611417632}
}

@article{ioannidis2005most,
  title = {Why Most Published Research Findings Are False},
  author = {John P. A. Ioannidis},
  journal = {PLoS Medicine},
  volume = {2},
  number = {8},
  pages = {e124},
  year = {2005},
  doi = {10.1371/journal.pmed.0020124}
}

@article{dodge2020finetuning,
  title = {Fine-Tuning Pretrained Language Models: Weight Initializations, Data Orders, and Early Stopping},
  author = {Jesse Dodge and Gabriel Ilharco and Roy Schwartz and Ali Farhadi and Hannaneh Hajishirzi and Noah A. Smith},
  journal = {arXiv preprint arXiv:2002.06305},
  year = {2020}
}

@inproceedings{dror2018hitchhiker,
  title = {The Hitchhiker's Guide to Testing Statistical Significance in Natural Language Processing},
  author = {Rotem Dror and Gili Baumer and Segev Shlomov and Roi Reichart},
  booktitle = {Proceedings of the 56th Annual Meeting of the Association for Computational Linguistics (ACL)},
  pages = {1383--1392},
  year = {2018},
  doi = {10.18653/v1/P18-1128}
}

@article{demsar2006statistical,
  title = {Statistical Comparisons of Classifiers over Multiple Data Sets},
  author = {Janez Dem{\v{s}}ar},
  journal = {Journal of Machine Learning Research},
  volume = {7},
  pages = {1--30},
  year = {2006}
}

@book{efron1993bootstrap,
  title = {An Introduction to the Bootstrap},
  author = {Bradley Efron and Robert J. Tibshirani},
  publisher = {Chapman and Hall/CRC},
  year = {1993},
  doi = {10.1201/9780429246593}
}

@inproceedings{bergstra2011algorithms,
  title = {Algorithms for Hyper-Parameter Optimization},
  author = {James Bergstra and R{\'e}mi Bardenet and Yoshua Bengio and Bal{\'a}zs K{\'e}gl},
  booktitle = {Advances in Neural Information Processing Systems (NeurIPS)},
  volume = {24},
  year = {2011}
}

@inproceedings{snoek2012practical,
  title = {Practical {Bayesian} Optimization of Machine Learning Algorithms},
  author = {Jasper Snoek and Hugo Larochelle and Ryan P. Adams},
  booktitle = {Advances in Neural Information Processing Systems (NeurIPS)},
  volume = {25},
  year = {2012}
}

@article{li2018hyperband,
  title = {Hyperband: A Novel Bandit-Based Approach to Hyperparameter Optimization},
  author = {Lisha Li and Kevin Jamieson and Giulia DeSalvo and Afshin Rostamizadeh and Ameet Talwalkar},
  journal = {Journal of Machine Learning Research},
  volume = {18},
  number = {185},
  pages = {1--52},
  year = {2018}
}

@incollection{feurer2019hyperparameter,
  title = {Hyperparameter Optimization},
  author = {Matthias Feurer and Frank Hutter},
  booktitle = {Automated Machine Learning: Methods, Systems, Challenges},
  editor = {Frank Hutter and Lars Kotthoff and Joaquin Vanschoren},
  publisher = {Springer},
  pages = {3--33},
  year = {2019},
  doi = {10.1007/978-3-030-05318-5_1}
}

@article{bischl2023hyperparameter,
  title = {Hyperparameter Optimization: Foundations, Algorithms, Best Practices, and Open Challenges},
  author = {Bernd Bischl and Martin Binder and Michel Lang and Tobias Pielok and Jakob Richter and Stefan Coors and Janek Thomas and Theresa Ullmann and Marc Becker and Anne-Laure Boulesteix and Difan Deng and Marius Lindauer},
  journal = {WIREs Data Mining and Knowledge Discovery},
  volume = {13},
  number = {2},
  pages = {e1484},
  year = {2023},
  doi = {10.1002/widm.1484}
}

@inproceedings{sarwar2001item,
  title = {Item-Based Collaborative Filtering Recommendation Algorithms},
  author = {Badrul Sarwar and George Karypis and Joseph Konstan and John Riedl},
  booktitle = {Proceedings of the 10th International Conference on World Wide Web (WWW)},
  pages = {285--295},
  year = {2001},
  doi = {10.1145/371920.372071}
}

@article{deshpande2004item,
  title = {Item-Based Top-{N} Recommendation Algorithms},
  author = {Mukund Deshpande and George Karypis},
  journal = {ACM Transactions on Information Systems},
  volume = {22},
  number = {1},
  pages = {143--177},
  year = {2004},
  doi = {10.1145/963770.963776}
}

@inproceedings{christoffel2015blockbusters,
  title = {Blockbusters and Wallflowers: Accurate, Diverse, and Scalable Recommendations with Random Walks},
  author = {Fabian Christoffel and Bibek Paudel and Chris Newell and Abraham Bernstein},
  booktitle = {Proceedings of the 9th ACM Conference on Recommender Systems (RecSys)},
  pages = {163--170},
  year = {2015},
  doi = {10.1145/2792838.2800180}
}

@article{paudel2017updatable,
  title = {Updatable, Accurate, Diverse, and Scalable Recommendations for Interactive Applications},
  author = {Bibek Paudel and Fabian Christoffel and Chris Newell and Abraham Bernstein},
  journal = {ACM Transactions on Interactive Intelligent Systems},
  volume = {7},
  number = {1},
  pages = {1:1--1:34},
  year = {2017},
  doi = {10.1145/2955101}
}

@inproceedings{ning2011slim,
  title = {{SLIM}: Sparse Linear Methods for Top-{N} Recommender Systems},
  author = {Xia Ning and George Karypis},
  booktitle = {Proceedings of the 11th IEEE International Conference on Data Mining (ICDM)},
  pages = {497--506},
  year = {2011},
  doi = {10.1109/ICDM.2011.134}
}

@article{koren2009matrix,
  title = {Matrix Factorization Techniques for Recommender Systems},
  author = {Yehuda Koren and Robert Bell and Chris Volinsky},
  journal = {Computer},
  volume = {42},
  number = {8},
  pages = {30--37},
  year = {2009},
  doi = {10.1109/MC.2009.263}
}

@inproceedings{hu2008collaborative,
  title = {Collaborative Filtering for Implicit Feedback Datasets},
  author = {Yifan Hu and Yehuda Koren and Chris Volinsky},
  booktitle = {Proceedings of the 8th IEEE International Conference on Data Mining (ICDM)},
  pages = {263--272},
  year = {2008},
  doi = {10.1109/ICDM.2008.22}
}

@inproceedings{liang2018variational,
  title = {Variational Autoencoders for Collaborative Filtering},
  author = {Dawen Liang and Rahul G. Krishnan and Matthew D. Hoffman and Tony Jebara},
  booktitle = {Proceedings of the 2018 World Wide Web Conference (WWW)},
  pages = {689--698},
  year = {2018},
  doi = {10.1145/3178876.3186150}
}

@inproceedings{kang2018sasrec,
  title = {Self-Attentive Sequential Recommendation},
  author = {Wang-Cheng Kang and Julian McAuley},
  booktitle = {Proceedings of the 2018 IEEE International Conference on Data Mining (ICDM)},
  pages = {197--206},
  year = {2018},
  doi = {10.1109/ICDM.2018.00035}
}

@article{jarvelin2002cumulated,
  title = {Cumulated Gain-Based Evaluation of {IR} Techniques},
  author = {Kalervo J{\"a}rvelin and Jaana Kek{\"a}l{\"a}inen},
  journal = {ACM Transactions on Information Systems},
  volume = {20},
  number = {4},
  pages = {422--446},
  year = {2002},
  doi = {10.1145/582415.582418}
}

@book{hutter2019automl,
  title = {Automated Machine Learning: Methods, Systems, Challenges},
  editor = {Frank Hutter and Lars Kotthoff and Joaquin Vanschoren},
  publisher = {Springer},
  year = {2019},
  doi = {10.1007/978-3-030-05318-5}
}

@inproceedings{yao2023react,
  title = {{ReAct}: Synergizing Reasoning and Acting in Language Models},
  author = {Shunyu Yao and Jeffrey Zhao and Dian Yu and Nan Du and Izhak Shafran and Karthik Narasimhan and Yuan Cao},
  booktitle = {International Conference on Learning Representations (ICLR)},
  year = {2023}
}

@inproceedings{jimenez2024swebench,
  title = {{SWE}-bench: Can Language Models Resolve Real-World {GitHub} Issues?},
  author = {Carlos E. Jimenez and John Yang and Alexander Wettig and Shunyu Yao and Kexin Pei and Ofir Press and Karthik Narasimhan},
  booktitle = {International Conference on Learning Representations (ICLR)},
  year = {2024}
}

@article{boiko2023autonomous,
  title = {Autonomous Chemical Research with Large Language Models},
  author = {Daniil A. Boiko and Robert MacKnight and Ben Kline and Gabe Gomes},
  journal = {Nature},
  volume = {624},
  pages = {570--578},
  year = {2023},
  doi = {10.1038/s41586-023-06792-0}
}

@article{romeraparedes2024funsearch,
  title = {Mathematical Discoveries from Program Search with Large Language Models},
  author = {Bernardino Romera-Paredes and Mohammadamin Barekatain and Alexander Novikov and Matej Balog and M. Pawan Kumar and Emilien Dupont and Francisco J. R. Ruiz and Jordan S. Ellenberg and Pengming Wang and Omar Fawzi and Pushmeet Kohli and Alhussein Fawzi},
  journal = {Nature},
  volume = {625},
  pages = {468--475},
  year = {2024},
  doi = {10.1038/s41586-023-06924-6}
}

@inproceedings{si2025can,
  title = {Can {LLMs} Generate Novel Research Ideas? {A} Large-Scale Human Study with 100+ {NLP} Researchers},
  author = {Chenglei Si and Diyi Yang and Tatsunori Hashimoto},
  booktitle = {International Conference on Learning Representations (ICLR)},
  year = {2025}
}

@article{starace2025paperbench,
  title = {{PaperBench}: Evaluating {AI}'s Ability to Replicate {AI} Research},
  author = {Giulio Starace and Oliver Jaffe and Dane Sherburn and James Aung and Jun Shern Chan and Leon Maksin and Rachel Dias and Evan Mays and Benjamin Kinsella and Wyatt Thompson and others},
  journal = {arXiv preprint arXiv:2504.01848},
  year = {2025}
}

@article{wijk2024rebench,
  title = {{RE-Bench}: Evaluating Frontier {AI} {R\&D} Capabilities of Language Model Agents against Human Experts},
  author = {Hjalmar Wijk and Tao Lin and Joel Becker and Sami Jawhar and Neev Parikh and Thomas Broadley and Lawrence Chan and Michael Chen and Josh Clymer and Jai Dhyani and others},
  journal = {arXiv preprint arXiv:2411.15114},
  year = {2024}
}

@article{jiang2025aide,
  title = {{AIDE}: {AI}-Driven Exploration in the Space of Code},
  author = {Zhengyao Jiang and Dominik Schmidt and Dhruv Srikanth and Dixing Xu and Ian Kaplan and Deniss Jacenko and Yuxiang Wu},
  journal = {arXiv preprint arXiv:2502.13138},
  year = {2025}
}

@article{gottweis2025coscientist,
  title = {Accelerating Scientific Discovery with Co-Scientist},
  author = {Juraj Gottweis and Wei-Hung Weng and Alexander Daryin and Tao Tu and Anil Palepu and Petar Sirkovic and Artiom Myaskovsky and Felix Weissenberger and Keran Rong and Ryutaro Tanno and others},
  journal = {arXiv preprint arXiv:2502.18864},
  year = {2025}
}

@article{novikov2025alphaevolve,
  title = {{AlphaEvolve}: A Coding Agent for Scientific and Algorithmic Discovery},
  author = {Alexander Novikov and Ng{\^a}n V{\~u} and Marvin Eisenberger and Emilien Dupont and Po-Sen Huang and Adam Zsolt Wagner and Sergey Shirobokov and Borislav Kozlovskii and Francisco J. R. Ruiz and Abbas Mehrabian and others},
  journal = {arXiv preprint arXiv:2506.13131},
  year = {2025}
}

@inproceedings{chen2025scienceagentbench,
  title = {{ScienceAgentBench}: Toward Rigorous Assessment of Language Agents for Data-Driven Scientific Discovery},
  author = {Ziru Chen and Shijie Chen and Yuting Ning and Qianheng Zhang and Boshi Wang and Botao Yu and Yifei Li and Zeyi Liao and Chen Wei and Zitong Lu and others},
  booktitle = {International Conference on Learning Representations (ICLR)},
  year = {2025}
}

@article{siegel2024corebench,
  title = {{CORE-Bench}: Fostering the Credibility of Published Research Through a Computational Reproducibility Agent Benchmark},
  author = {Zachary S. Siegel and Sayash Kapoor and Nitya Nadgir and Benedikt Stroebl and Arvind Narayanan},
  journal = {arXiv preprint arXiv:2409.11363},
  year = {2024}
}
